\documentclass[10pt,twocolumn]{article}
\usepackage[letterpaper,top=0.75in,bottom=0.75in,left=0.7in,right=0.7in,columnsep=0.26in]{geometry}
\usepackage[T1]{fontenc}
\usepackage{newpxtext}
\usepackage{newpxmath}
\usepackage[scaled=0.90]{FiraSans}
\usepackage[scaled=0.85]{zi4}
\usepackage{microtype}
\usepackage{graphicx}
\usepackage{booktabs}
\usepackage{colortbl}
\usepackage{amsmath}
\usepackage[numbers,sort&compress]{natbib}
\usepackage{xcolor}
\definecolor{ink}{HTML}{111827}
\definecolor{muted}{HTML}{4B5563}
\definecolor{accent}{HTML}{1D4ED8}
\definecolor{cardbg}{HTML}{F4F6FA}
\definecolor{cardborder}{HTML}{DCE3EE}
\definecolor{rowtint}{HTML}{F6F8FC}
\usepackage[colorlinks=true,linkcolor=accent,citecolor=accent,urlcolor=accent]{hyperref}
\usepackage{caption}
\usepackage{titlesec}
\usepackage{tikz}
\usetikzlibrary{positioning,calc,arrows.meta}
\usepackage{etoolbox}
\usepackage{float}

\AtBeginEnvironment{tabular}{\sffamily\renewcommand{\arraystretch}{1.2}}
\titleformat{\section}{\large\sffamily\bfseries\color{ink}}{\thesection}{0.55em}{}
\titleformat{\subsection}{\normalsize\sffamily\bfseries\color{ink}}{\thesubsection}{0.55em}{}
\titlespacing*{\section}{0pt}{1.3ex plus 0.3ex}{0.5ex}
\titlespacing*{\subsection}{0pt}{1.0ex plus 0.2ex}{0.35ex}
\graphicspath{{figures/}}

\newcommand{\ok}{\textcolor{green!45!black}{+}}
\newcommand{\no}{\textcolor{red!70!black}{$-$}}
\newcommand{\eq}{$\circ$}

\begin{document}
\color{ink}

\twocolumn[{%
{\raggedright
{\LARGE\sffamily\bfseries Crescent Moon: One-Pass Object Detection\\ from a Small Vision-Language Model\par}
\vspace{0.45em}
{\normalsize\sffamily Jakob Frick \quad\textcolor{muted}{TBD Company} \quad\textcolor{muted}{\texttt{jakob@tbdcompany.ai}}\par}
\vspace{0.25em}
{\small\sffamily
\textbf{Code:} \href{https://github.com/koogle/crescent-moon}{\texttt{github.com/koogle/crescent-moon}} \quad
\textbf{Weights:} \href{https://huggingface.co/jfrick/crescent-moon}{\texttt{huggingface.co/jfrick/crescent-moon}}\par}
\vspace{0.45em}
{\color{cardborder}\hrule height 0.8pt}
}
\vspace{0.7em}

\noindent\begin{tikzpicture}
\node[
  fill=cardbg, draw=cardborder, line width=0.6pt, rounded corners=4pt,
  inner xsep=11pt, inner ysep=8pt, text width=\textwidth-22pt, align=justify
] {%
  {\sffamily\bfseries\small Abstract}\\[3pt]
  \small
  During pretraining, small vision-language models (VLMs) learn a visual understanding of the world, but due to the causal generation of responses VLMs are often too slow for object detection. Inspired by diffusion-based drafting for
  language models, we implement VLM object detection as a one-pass task: we add learnable slots to a frozen Moondream~2 model (1.9B), fill them in a single forward pass, and decode them through the model's existing representations.
  We train a set of low-rank adapters and a linear objectness head (predicting whether a slot holds an object) on 46k COCO and 17.7k teacher-labelled images.
  On our COCO val2017 evaluation split, Crescent Moon achieves 0.696 F1 at IoU 0.5 in 90\,ms per image on one L40S, predicting across a fixed 80-class vocabulary without per-image class prompts. Moondream~3.1 (9.3B), prompted with the ground-truth classes present in each image, achieves 0.684 in 204\,ms. On unseen Pascal VOC 2007, Crescent Moon scores 0.857 versus Moondream~3.1's 0.862 (50\,ms vs.\ 96\,ms). Contrary to a dedicated model such as YOLO11x, this detector is more robust to domain shift.
  Because its latency does not grow with the number of categories (90\,ms/image on COCO and 104\,ms/frame on two tested MOT17 street scenes on one L40S), it is practical for continuous detection on video streams.
  We found small-object recall to be worse than either Moondream model, but we can close this gap through tiling, which is a lever to
  trade off speed against recall.%
};
\end{tikzpicture}
\vspace{0.6em}

\begin{center}
\definecolor{cMD2}{HTML}{2A78D6}
\definecolor{cMD3}{HTML}{EDA100}
\definecolor{cSlot}{HTML}{E34948}
\definecolor{cGrid}{HTML}{E5E7EB}
\definecolor{cSurf}{HTML}{FCFCFB}
\resizebox{\textwidth}{!}{%
\begin{tikzpicture}[
  font=\scriptsize\sffamily, x=1cm, y=1cm,
  gridl/.style={cGrid, line width=0.45pt},
  ax/.style={black!35, line width=0.55pt},
  md2/.style={cMD2, fill=cMD2, draw=white, line width=0.5pt},
  md3/.style={cMD3, fill=cMD3, draw=white, line width=0.5pt},
  sfast/.style={cSlot, fill=cSlot, draw=white, line width=0.5pt},
  stile/.style={cSlot, fill=white, draw=cSlot, line width=1.1pt},
  ptlab/.style={font=\tiny\sffamily, text=ink},
]

\begin{scope}[shift={(0,0)}]
  \fill[cSurf] (0,0) rectangle (3.2,2.1);
  \foreach \y/\yl in {0/0.45, 0.525/0.55, 1.05/0.65, 1.575/0.75, 2.1/0.85} {
    \draw[gridl] (0,\y)--(3.2,\y);
    \node[anchor=east, font=\tiny\sffamily, text=muted] at (-0.05,\y) {\yl};
  }
  \foreach \x/\xl in {0/0, 1.28/0.1, 2.56/0.2} {
    \draw[gridl] (\x,0)--(\x,2.1);
    \node[anchor=north, font=\tiny\sffamily, text=muted] at (\x,-0.04) {\xl};
  }
  \draw[ax] (0,0)--(3.2,0); \draw[ax] (0,0)--(0,2.1);
  \node[anchor=south west, font=\scriptsize\sffamily\bfseries, text=ink] at (0,2.18) {COCO Precision};
  \draw[cSlot!55, densely dashed, line width=0.7pt] (1.152,1.843)--(2.854,1.517);
  \path[md2] (2.778,0.357) +(0,0.095)--+(0.095,0)--+(0,-0.095)--+(-0.095,0)--cycle;
  \node[ptlab, anchor=east] at (2.648,0.357) {.518};
  \path[md3] (2.611,1.118) +(0,0.095)--+(0.095,0)--+(0,-0.095)--+(-0.095,0)--cycle;
  \node[ptlab, anchor=east] at (2.481,1.118) {.663};
  \draw[sfast] (1.152,1.843) circle (0.09);
  \node[ptlab, anchor=west] at (1.272,1.863) {.801};
  \draw[stile] (2.854,1.517) circle (0.085);
  \node[ptlab, anchor=south east] at (2.814,1.577) {.739};
\end{scope}

\begin{scope}[shift={(3.95,0)}]
  \fill[cSurf] (0,0) rectangle (3.2,2.1);
  \foreach \y/\yl in {0/0.55, 0.525/0.60, 1.05/0.65, 1.575/0.70, 2.1/0.75} {
    \draw[gridl] (0,\y)--(3.2,\y);
    \node[anchor=east, font=\tiny\sffamily, text=muted] at (-0.05,\y) {\yl};
  }
  \foreach \x/\xl in {0/0, 1.28/0.1, 2.56/0.2} {
    \draw[gridl] (\x,0)--(\x,2.1);
    \node[anchor=north, font=\tiny\sffamily, text=muted] at (\x,-0.04) {\xl};
  }
  \draw[ax] (0,0)--(3.2,0); \draw[ax] (0,0)--(0,2.1);
  \node[anchor=south west, font=\scriptsize\sffamily\bfseries, text=ink] at (0,2.18) {COCO Recall};
  \draw[cSlot!55, densely dashed, line width=0.7pt] (1.152,0.693)--(2.854,1.428);
  \path[md2] (2.778,1.522) +(0,0.095)--+(0.095,0)--+(0,-0.095)--+(-0.095,0)--cycle;
  \node[ptlab, anchor=east] at (2.648,1.522) {.695};
  \path[md3] (2.611,1.648) +(0,0.095)--+(0.095,0)--+(0,-0.095)--+(-0.095,0)--cycle;
  \node[ptlab, anchor=south east] at (2.571,1.708) {.707};
  \draw[sfast] (1.152,0.693) circle (0.09);
  \node[ptlab, anchor=north] at (1.152,0.573) {.616};
  \draw[stile] (2.854,1.428) circle (0.085);
  \node[ptlab, anchor=north] at (2.854,1.308) {.686};
\end{scope}

\begin{scope}[shift={(8.1,0)}]
  \fill[cSurf] (0,0) rectangle (3.2,2.1);
  \foreach \y/\yl in {0/0.74, 0.7/0.78, 1.4/0.82, 2.1/0.86} {
    \draw[gridl] (0,\y)--(3.2,\y);
    \node[anchor=east, font=\tiny\sffamily, text=muted] at (-0.05,\y) {\yl};
  }
  \foreach \x/\xl in {0/0, 1.28/0.1, 2.56/0.2} {
    \draw[gridl] (\x,0)--(\x,2.1);
    \node[anchor=north, font=\tiny\sffamily, text=muted] at (\x,-0.04) {\xl};
  }
  \draw[ax] (0,0)--(3.2,0); \draw[ax] (0,0)--(0,2.1);
  \node[anchor=south west, font=\scriptsize\sffamily\bfseries, text=ink] at (0,2.18) {VOC Precision};
  \draw[cSlot!55, densely dashed, line width=0.7pt] (0.64,1.47)--(2.586,0.823);
  \path[md2] (1.088,1.033) +(0,0.095)--+(0.095,0)--+(0,-0.095)--+(-0.095,0)--cycle;
  \node[ptlab, anchor=north] at (1.088,0.913) {.799};
  \path[md3] (1.229,1.417) +(0,0.095)--+(0.095,0)--+(0,-0.095)--+(-0.095,0)--cycle;
  \node[ptlab, anchor=west] at (1.349,1.437) {.821};
  \draw[sfast] (0.64,1.47) circle (0.09);
  \node[ptlab, anchor=south] at (0.640,1.580) {.824};
  \draw[stile] (2.586,0.823) circle (0.085);
  \node[ptlab, anchor=north] at (2.586,0.703) {.787};
\end{scope}

\begin{scope}[shift={(12.05,0)}]
  \fill[cSurf] (0,0) rectangle (3.2,2.1);
  \foreach \y/\yl in {0/0.88, 0.7/0.90, 1.4/0.92, 2.1/0.94} {
    \draw[gridl] (0,\y)--(3.2,\y);
    \node[anchor=east, font=\tiny\sffamily, text=muted] at (-0.05,\y) {\yl};
  }
  \foreach \x/\xl in {0/0, 1.28/0.1, 2.56/0.2} {
    \draw[gridl] (\x,0)--(\x,2.1);
    \node[anchor=north, font=\tiny\sffamily, text=muted] at (\x,-0.04) {\xl};
  }
  \draw[ax] (0,0)--(3.2,0); \draw[ax] (0,0)--(0,2.1);
  \node[anchor=south west, font=\scriptsize\sffamily\bfseries, text=ink] at (0,2.18) {VOC Recall};
  \draw[cSlot!55, densely dashed, line width=0.7pt] (0.64,0.42)--(2.586,1.47);
  \path[md2] (1.088,1.015) +(0,0.095)--+(0.095,0)--+(0,-0.095)--+(-0.095,0)--cycle;
  \node[ptlab, anchor=south] at (1.088,1.125) {.909};
  \path[md3] (1.229,0.945) +(0,0.095)--+(0.095,0)--+(0,-0.095)--+(-0.095,0)--cycle;
  \node[ptlab, anchor=west] at (1.349,0.965) {.907};
  \draw[sfast] (0.64,0.42) circle (0.09);
  \node[ptlab, anchor=north] at (0.640,0.300) {.892};
  \draw[stile] (2.586,1.47) circle (0.085);
  \node[ptlab, anchor=south] at (2.586,1.580) {.922};
\end{scope}

\node[font=\scriptsize\sffamily, text=muted] at (7.6, -0.45) {Seconds per image on one L40S};
\node[anchor=center] at (7.6, -0.95) {%
  \tikz[baseline=-0.5ex]{\fill[cMD2] (0,0.09)--(0.09,0)--(0,-0.09)--(-0.09,0)--cycle;}\;Moondream 2\qquad
  \tikz[baseline=-0.5ex]{\fill[cMD3] (0,0.09)--(0.09,0)--(0,-0.09)--(-0.09,0)--cycle;}\;Moondream 3.1\qquad
  \tikz[baseline=-0.5ex]{\fill[cSlot] (0,0) circle (0.085);}\;CM, fast\qquad
  \tikz[baseline=-0.5ex]{\draw[cSlot, fill=white, line width=1pt] (0,0) circle (0.08);}\;CM, tiled (2$\times$2)%
};
\end{tikzpicture}}

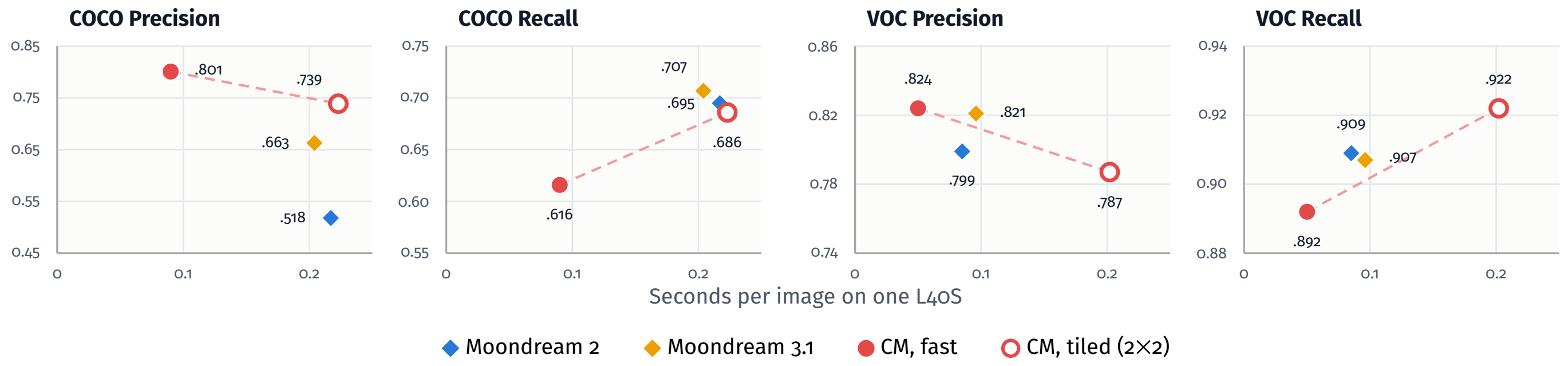
\captionof{figure}{Precision and recall at IoU 0.5 against latency per image on COCO and Pascal VOC 2007.}
\label{fig:speed}
\end{center}
\vspace{0.3em}
}]

\section{Introduction}
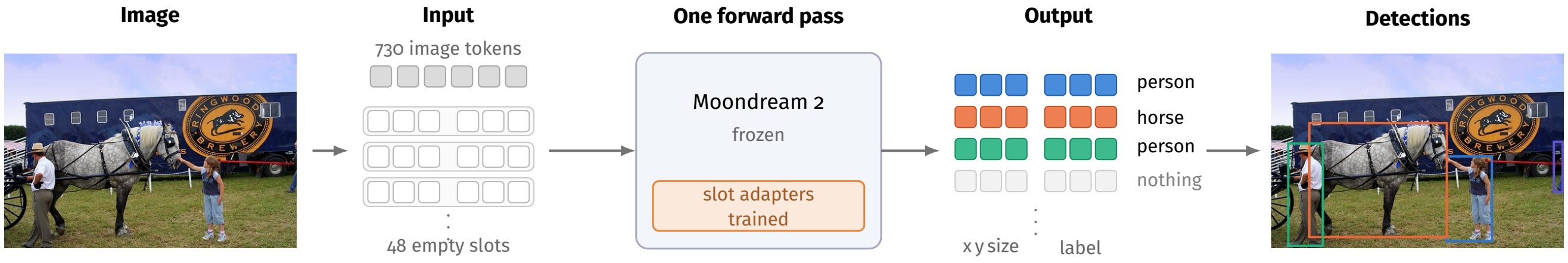
\begin{figure*}[t]
\centering
\definecolor{slotA}{HTML}{2A78D6}\definecolor{slotB}{HTML}{EB6834}
\definecolor{slotC}{HTML}{1BAF7A}\definecolor{slotD}{HTML}{6250D6}
\definecolor{frozenfill}{HTML}{F2F5FA}\definecolor{trained}{HTML}{E8833A}
\resizebox{0.96\textwidth}{!}{%
\begin{tikzpicture}[
  font=\footnotesize\sffamily, x=1cm, y=1cm,
  tok/.style={minimum size=0.25cm, inner sep=0, rounded corners=1.2pt, draw=black!35, fill=black!14},
  empty/.style={minimum size=0.25cm, inner sep=0, rounded corners=1.2pt, draw=black!28, fill=white},
  full/.style={minimum size=0.25cm, inner sep=0, rounded corners=1.2pt, draw=#1!80!black, fill=#1!85},
  none/.style={minimum size=0.25cm, inner sep=0, rounded corners=1.2pt, draw=black!20, fill=black!5},
  slotbox/.style={rounded corners=2.2pt, draw=black!22, fill=black!2, line width=0.4pt},
  lab/.style={font=\scriptsize\sffamily, text=black!60, align=center},
  head/.style={font=\footnotesize\sffamily\bfseries, align=center},
  arr/.style={-{Latex[length=1.8mm]}, black!55, thick},
]
\node[inner sep=0] (in) at (0,0) {\includegraphics[height=2.3cm]{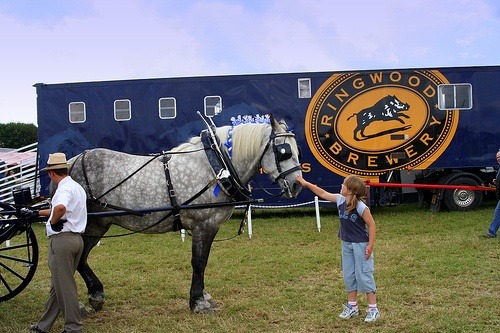}};
\node[head] at (0,1.58) {Image};
\draw[arr] (1.92,0) -- (2.35,0);

\node[head] at (3.53,1.58) {Input};
\node[lab] at (3.53,1.20) {730 image tokens};
\foreach \i in {0,...,5} \node[tok] at (2.73+\i*0.32,0.88) {};
\foreach \r in {0,...,2} {
  \draw[slotbox] (2.52,0.52-\r*0.42) rectangle (4.54,0.18-\r*0.42);
  \foreach \i in {0,1,2} \node[empty] at (2.7+\i*0.30,0.35-\r*0.42) {};
  \foreach \i in {0,1,2} \node[empty] at (3.76+\i*0.30,0.35-\r*0.42) {};
}
\node[font=\scriptsize, text=black!55] at (3.53,-0.80) {$\vdots$};
\node[lab] at (3.53,-1.14) {48 empty slots};

\draw[arr] (4.72,0) -- (5.75,0);
\draw[draw=blue!30!black!35, fill=frozenfill, rounded corners=4pt, line width=0.6pt] (5.75,-1.16) rectangle (8.65,1.16);
\node[align=center] at (7.20,0.40) {Moondream 2\\[1pt]\scriptsize\color{black!60} frozen};
\draw[draw=trained, fill=trained!18, rounded corners=2pt, line width=0.6pt] (5.95,-0.95) rectangle (8.45,-0.36);
\node[font=\scriptsize\sffamily, text=trained!70!black, align=center] at (7.20,-0.655) {slot adapters\\trained};
\node[head] at (7.20,1.58) {One forward pass};
\draw[arr] (8.65,0) -- (9.35,0);

\node[head] at (10.75,1.58) {Output};
\foreach \c/\t/\r in {slotA/person/0,slotB/horse/1,slotC/person/2} {
  \foreach \i in {0,1,2} \node[full=\c] at (9.65+\i*0.30,0.78-\r*0.38) {};
  \foreach \i in {0,1,2} \node[full=\c] at (10.71+\i*0.30,0.78-\r*0.38) {};
  \node[anchor=west, font=\scriptsize\sffamily] at (11.55,0.78-\r*0.38) {\t};
}
\foreach \i in {0,1,2} \node[none] at (9.65+\i*0.30,-0.36) {};
\foreach \i in {0,1,2} \node[none] at (10.71+\i*0.30,-0.36) {};
\node[anchor=west, font=\scriptsize\sffamily, text=black!50] at (11.55,-0.36) {nothing};
\node[font=\scriptsize, text=black!55] at (10.48,-0.74) {$\vdots$};
\node[lab] at (9.95,-1.14) {x\,y\,size};
\node[lab] at (11.01,-1.14) {label};

\node[inner sep=0] (out) at (15.0,0) {\includegraphics[height=2.3cm]{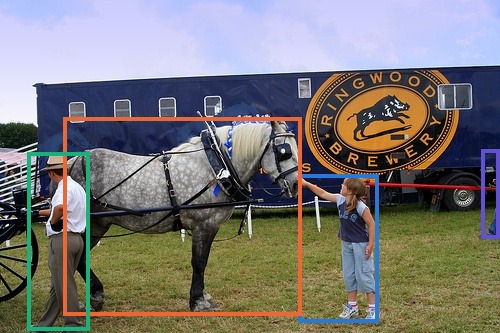}};
\node[head] at (15.0,1.58) {Detections};
\draw[arr] (12.50,0) -- (13.15,0);
\end{tikzpicture}}
\caption{48 empty 6-token slots appended to frozen Moondream~2 image tokens and filled in
one forward pass.}
\label{fig:architecture}
\end{figure*}

Object detection has been one of the core use cases of machine learning for over a
decade. Vision-language models (VLMs) localise objects by emitting coordinate
tokens~\citep{chen2022pix2seq}, but their causal nature means decoding is sequential and prompt-conditioned.
For example, Moondream~2's \texttt{detect}~\citep{moondream} applies three decoder steps per box and one
call per phrase, so latency grows with the number of objects in the images and the number of possible categories. This makes VLMs impractical for fast detection.

Set prediction (DETR~\citep{carion2020detr}) follows a different approach: a fixed set of
queries each returns a box or ``no object''. It underpins modern real-time
detectors like RF-DETR~\citep{robinson2026rfdetr}. Inspired by masked-diffusion drafting
in language models~\citep{sahoo2024mdlm,nie2025llada}, we ask whether a similar parallel
approach lets a small VLM perform object detection fast.

We append 48 slots to a frozen Moondream~2 model and train 50--100M low-rank adapter parameters
(Section~\ref{sec:method}) for object detection. We found a single pass is enough, as extra diffusion steps
do not improve detection quality. On an 11k-image ablation, reading boxes through Moondream's pretrained coordinate bins rather than regressing four coordinates directly raises COCO F1 at IoU 0.5 from 0.429 to 0.563 (Table~\ref{tab:ablate}), showing why reusing the VLM's representations is worthwhile. The detection head matches Moondream~3.1 (9.3B)~\citep{moondream31} on COCO
and VOC in $2.3\times$ and $1.9\times$ less time (Fig.~\ref{fig:speed},
Table~\ref{tab:main}). Importantly, the runtime does not depend on the number of categories, which
makes continuous detection on streamed video practical (Table~\ref{tab:video}). It detects fewer very small objects. We improve this by adding additional tiles as an input.
Our goal with Crescent Moon (CM) is reliable rather than exhaustive detection.

\section{Method}\label{sec:method}
Moondream~2 turns an input image into 730 visual tokens to which we append 48 learnable slots. Each slot has six positions: centre $x$, centre $y$, size, and three label tokens
(enough for every COCO class, Fig.~\ref{fig:architecture}). During a single forward pass, the slots are filled. We found that instead of implementing new box or class heads, it is better to use Moondream~2's frozen coordinate, size, and vocabulary heads.
A linear objectness layer is the only new output of the model. It predicts whether a slot holds an object or
is empty. Initially, we considered this the first step of masked-diffusion decoding~\citep{sahoo2024mdlm,nie2025llada}, where all
blank positions are predicted together, but found that one pass already saturates on quality.

Moondream is frozen during training and we train slot embeddings, an objectness layer,
and rank-64 (or rank-128) LoRA adapters~\citep{hu2022lora} which are active at the slot positions
(50M or 100M parameters). Inspired by DETR~\citep{carion2020detr}, Hungarian
matching pairs each labelled box with the closest slot during training.
The loss is calculated on paired slots as coordinate and label cross-entropy (plus L1 for regularisation) and
GIoU box loss~\citep{rezatofighi2019giou}. Unmatched slots are trained as empty boxes (20k
steps, batch size 16, 2--4 hours on one H100). In total, we train on 46k COCO train2017
images~\citep{lin2014coco} plus 17.7k images labelled by Gemini~4 Carbon from Open Images~\citep{kuznetsova2020openimages} and
Objects365~\citep{shao2019objects365}.\footnote{We picked that teacher by comparing 12 VLMs through
OpenRouter on 200 COCO images (0.756 F1, \$120 for 21k labelled images
before filtering).}

At inference, each slot is scored as $s = p_{\text{obj}} \cdot p_{\text{label}} \cdot p_{\text{box}}^{1/4}$
(objectness, label confidence, and box confidence), and same-class boxes overlapping at $\text{IoU}\ge 0.5$ are
merged with weighted boxes fusion~\citep{solovyev2021wbf}. The vision encoder
shrinks the image to a $27\times27$ grid, which we found to be problematic for small objects. Therefore, we added an optional $2\times2$ overlapping tile
pass~\citep{akyon2022sahi}. It helps to detect small objects but at $2.5\times$ the latency. Thresholds
were chosen on 500 held-out COCO val2017 images.

\begin{table*}[t]
\centering\small\setlength{\tabcolsep}{8pt}
\begin{tabular}{@{}lccccr@{}}
\toprule
Model & COCO & VOC & COCO-O & Generated & s/img \\
\midrule
Moondream 2 \texttt{detect} & .594 & .850 & .773 & .641 & .217 \\
Moondream 3.1 & .684 & \textbf{.862} & \textbf{.781} & \textbf{.795} & .204 \\
YOLO11x & \textbf{.721} & .843 & .520 & .734 & \textbf{.018} \\
\midrule
\rowcolor{rowtint} CM & .696 & .857 & .772 & .786 & .090 \\
\rowcolor{rowtint} CM, with tiles & .711 & .849 & .775 & .791 & .223 \\
\bottomrule
\end{tabular}
\caption{F1$_{.5}$ across four test sets and COCO latency (one L40S). Moondream is
prompted with present ground-truth classes, while YOLO and Crescent Moon (CM, rank 128) run
unprompted. Table~\ref{tab:baselines} adds more baselines.}
\label{tab:main}
\end{table*}

\section{Experiments}

We compare our model against Moondream~2, Moondream~3.1, and the COCO-trained detector
YOLO11x~\citep{yolo11} (57M) on four test sets (Table~\ref{tab:main}).
Table~\ref{tab:baselines} in the appendix additionally shows YOLO11n, RF-DETR~\citep{robinson2026rfdetr},
the open-vocabulary OWLv2~\citep{minderer2023owlv2}, and rank-64 CM. For the rest of this section, when we refer to Crescent Moon (CM),
we refer to the rank-128 variant. It matches rank~64 in speed while adding 1.4 points on VOC (Table~\ref{tab:baselines}).
The test sets are the 4{,}452 COCO val2017 images\footnote{Outside our 500-image tuning split.}, the full Pascal VOC 2007 test set (4{,}952
images, zero tuning), COCO-O~\citep{mao2023cocoo}, and \emph{Generated} (3{,}950 unseen
text-to-image samples across 88 styles labelled by Gemini~4 Carbon). All inference ran on one L40S GPU. All scores are F1 at
IoU 0.5.

On COCO and VOC, CM reaches 0.696 and 0.857 F1 compared to Moondream~3.1's 0.684 and 0.862: it
is 1.2 points ahead on COCO (95\% interval 0.0 to 2.4) and 0.5 behind on VOC ($-1.0$ to
0.0). Importantly, it gains 10 points over its base model, Moondream~2 (Table~\ref{tab:main}). We believe this is due to the teacher-labelled post-training.

We can trade precision against recall via the score threshold (Fig.~\ref{fig:pr}), since we also emit a confidence score. At the chosen threshold (0.31 without tiles, 0.33 with tiles), CM has higher precision and lower recall
(Fig.~\ref{fig:speed}, Table~\ref{tab:coco}). We find that most misses are smaller than one feature-grid cell (sub-cell
recall 0.19 vs.\ 0.32). Accordingly, adding $2\times2$ tiles closes that gap on
COCO (0.32), though not on VOC where objects tend to be larger.

Filling the slots accounts for only about 20\% of the forward pass (0.016\,s), whereas the frozen vision encoder takes roughly 60\% (0.046\,s, with the remaining 20\% spent on the image prefix).
On a 100-image COCO val2017 subset, runtime does not increase with the number of categories and stays flat at 0.082\,s (compared to 0.090\,s across the full 4{,}452-image split).
In contrast, Moondream~2 scales with all categories to 1.52\,s and Moondream~3.1 to
2.67\,s, with a high false-positive rate for absent categories (71\% for Moondream~3.1).

Dedicated detectors on COCO are superior to our model: YOLO11x and RF-DETR-M score 2.5 and 3.5 points
above CM in a fifth of the time. The gap is even wider for COCO's Average Precision (AP), which rewards long
ranked lists (Table~\ref{tab:coco}). Unsurprisingly, if an image is in-distribution for COCO and only
COCO categories matter, a dedicated detector is a much better choice.
Under distribution shift---on COCO-O---YOLO11x drops to 0.520 F1 and RF-DETR-M to 0.543, while CM holds at 0.772
(Tables~\ref{tab:main} and~\ref{tab:baselines}). OWLv2 does not exhibit as much degradation, but
trails CM on every test set at five times the latency. One hypothesis is that CM retains the core visual understanding of its base VLM, though the additional teacher-labelled training data may also contribute.
Adding further teacher-labelled data pushes its precision-recall curve closer to
Moondream~3.1 (Fig.~\ref{fig:pr}).

At 104\,ms/frame on unprompted inference, object detection in live video with CM becomes practical at $\sim$10\,Hz. We only do basic exploration of this here. On two MOT17~\citep{milan2016mot16} street scenes (people only), CM beats
Moondream~3.1 in half the time (Table~\ref{tab:video}). Frame-by-frame inference flickers on 10--18\% of detected people. A simple 1-frame
persistence tracker reduces this flickering to 9--12\% at no cost to F1 or latency.
To test OOD video qualitatively, we also ran unprompted inference on 100 frames sampled every 5\,s from the 1941 animated short \emph{Superman: The Mad Scientist} (Table~\ref{tab:superman}, Fig.~\ref{fig:superman}): at its COCO-tuned threshold, fast CM detects objects in 82\% of frames (1.54 boxes/frame in 0.095\,s/frame, including 16 \texttt{bird} and 6 \texttt{airplane} detections), compared to 67\% (1.17 boxes/frame in 0.020\,s/frame, 5 \texttt{bird} and 0 \texttt{airplane}) for YOLO11x.

We give our ablations (Table~\ref{tab:ablate}) and present three ideas that made object detection better: (1) reading boxes through Moondream's coordinate head instead of regressing four
numbers directly, (2) scaling data with teacher distillation, and (3) confidence-weighted fusion.
We found that running additional diffusion passes yields no gain over a single one. Our initial idea of applying iterative diffusion did not matter for the task.

We explored mobile and browser usage, and quantized Moondream~2 to 4 bits (3.9\,GB $\rightarrow$ 1.1\,GB). Training the slot head directly on the 4-bit backbone recovers 1.5 of the 4.5 COCO F1 points lost to quantization, but loses 2 points on VOC. It matches the BF16-trained head in the single-crop mobile configuration (0.654 vs.\ 0.655).
On our quantized version, single-crop rank-64 COCO F1 drops to 0.654, while COCO-O holds at 0.721 (20 points above YOLO11x).

\section{Limitations}
The biggest limitation is the vocabulary: the slot head is fixed to COCO's 80 categories. Supporting larger vocabularies like LVIS or free-form expressions (which could refer back to the prompt) was not covered in this work.
We also find that the vision encoder's $27\times27$ grid
limits spatial resolution, leading to the head missing more small objects than Moondream~3.1 without tiling. There are also two evaluation limitations: both Moondream~2 and
Moondream~3.1 have likely seen COCO during pretraining (making Pascal VOC and COCO-O the
more reliable comparisons), and all latency numbers were measured on a single GPU model (L40S).

\section{Conclusion and Future Work}
We have demonstrated that a small VLM can perform object detection in a single forward
pass, without iterative diffusion steps or per-category prompting. Extending a frozen
Moondream~2 (1.9B) with 48 slots and 50--100M adapter parameters returns every object of
every category at once, matching Moondream~3.1 (9.3B) on COCO and VOC in $2.3\times$ and $1.9\times$ less time (90\,ms vs.\ 204\,ms on COCO; 50\,ms vs.\ 96\,ms on VOC) while keeping OOD robustness on COCO-O and $\sim$100\,ms unprompted latency (104\,ms/frame on MOT17) for streamed video.

We believe a natural extension of this work is to apply slots across video frames so the
model tracks as it detects. We would expect this to reduce the vision-encoder drawback on static regions or small-object
tiles. Passing the previous frame's boxes as partially revealed slots would let each slot stay with its
object across frames.

Additionally, moving beyond COCO's 80 classes to larger or open-vocabulary labels is a clear next step. We expect multi-step diffusion refinement to matter more for longer, more diverse labels with multi-token phrases.

\bibliographystyle{abbrvnat}\bibliography{references}

\clearpage
\onecolumn
\appendix
\raggedbottom
\AtBeginEnvironment{tabular}{\sffamily\renewcommand{\arraystretch}{1.1}}
\setlength{\intextsep}{8pt plus 2pt minus 2pt}
{\raggedright
{\Large\sffamily\bfseries Appendix\par}
\vspace{0.4em}
{\color{cardborder}\hrule height 0.8pt}
}
\vspace{0.6em}

\section{Ablations}
Table~\ref{tab:ablate} shows each change by itself (\ok{} helped, \eq{} within the
$\sim$1.5-point paired-bootstrap noise, \no{} hurt). Mean-teacher self-training hurt slightly. Separately from the slot head, custom fused CUDA kernels for Moondream~2's
sequential decoder cut its per-box cost by $1.85\times$ (close to, though not
bit-identical with, eager PyTorch).

\begin{table}[H]
\centering\small\setlength{\tabcolsep}{6pt}
\caption{COCO F1$_{.5}$ before and after each change (secondary effects in parentheses).}
\label{tab:ablate}
\begin{tabular}{@{}clr@{}}
\toprule
& Change & F1$_{.5}$ \\
\midrule
\ok & Coordinate bins instead of regressed boxes (11k img.) & .429$\rightarrow$.563 \\
\ok & 4$\times$ data, 3$\times$ steps & .563$\rightarrow$.622 \\
\ok & Keep small objects (small recall .10$\rightarrow$.26) & .622$\rightarrow$.636 \\
\ok & LoRA rank 16$\rightarrow$64 & .636$\rightarrow$.657 \\
\ok & + 18k teacher-labelled images & .657$\rightarrow$.673 \\
\ok & Combined score, duplicate removal & .674$\rightarrow$.694 \\
\ok & Fusion at IoU 0.5, box confidence$^{1/4}$ & .700$\rightarrow$.707 \\
\ok & $2\times2$ tiles (recall $<$1 cell .20$\rightarrow$.37) & .707$\rightarrow$.718 \\
\eq & LoRA rank 64$\rightarrow$128 (VOC +.018) & .694$\rightarrow$.700 \\
\eq & 2--3 decoding passes instead of 1 & unchanged \\
\eq & No denoising pass in training & .705$\rightarrow$.705 \\
\eq & Category prompts before the slots & .705$\rightarrow$.702 \\
\eq & Size-weighted loss (recall $<$1 cell +.03) & .705$\rightarrow$.700 \\
\eq & Human O365/OI labels for teacher's (VOC +.013) & .705$\rightarrow$.698 \\
\eq & Small-object tile crops in training (VOC +.017) & .705$\rightarrow$.696 \\
\no & Two slot groups by object size (23k img.) & .590$\rightarrow$.549 \\
\no & Objectness target = matched IoU (small recall $-$.07) & .636$\rightarrow$.631 \\
\no & ``Nothing'' only near labelled objects & .636$\rightarrow$.568 \\
\no & Teacher labels only, no COCO (17.7k vs.\ 46k img.) & .694$\rightarrow$.681 \\
\no & Teacher's labels for COCO's, same 22k img. & .692$\rightarrow$.678 \\
\no & + teacher boxes COCO lacks, same 22k img. (tiled small R .37$\rightarrow$.41) & .692$\rightarrow$.678 \\
\no & EMA self-training, ignore confident slots & .694$\rightarrow$.685 \\
\bottomrule
\end{tabular}
\end{table}

\clearpage
\section{Detailed Metrics: COCO and Video}

\begin{table}[H]
\centering\small\setlength{\tabcolsep}{8pt}
\caption{All models: F1$_{.5}$ across four test sets and COCO latency (one L40S).
Moondream and OWLv2 are prompted with present ground-truth classes; YOLO, RF-DETR, and
CM run unprompted. Rank is the size of the slot adapters.}
\label{tab:baselines}
\begin{tabular}{@{}lccccr@{}}
\toprule
Model & COCO & VOC & COCO-O & Generated & s/img \\
\midrule
Moondream 2 \texttt{detect} & .594 & .850 & .773 & .641 & .217 \\
Moondream 3.1 & .684 & \textbf{.862} & \textbf{.781} & .795 & .204 \\
OWLv2-L & .489 & .643 & .616 & .689 & .461 \\
YOLO11n & .606 & .771 & .410 & .582 & \textbf{.012} \\
YOLO11x & .721 & .843 & .520 & .734 & .018 \\
RF-DETR-M & \textbf{.731} & .855 & .543 & .766 & .013 \\
\midrule
\rowcolor{rowtint} CM, rank 64 & .693 & .843 & .765 & .779 & .094 \\
\rowcolor{rowtint} CM, rank 64, with tiles & .706 & .844 & .773 & \textbf{.796} & .224 \\
\rowcolor{rowtint} CM, rank 128 & .696 & .857 & .772 & .786 & .090 \\
\rowcolor{rowtint} CM, rank 128, with tiles & .711 & .849 & .775 & .791 & .223 \\
\bottomrule
\end{tabular}
\end{table}

\begin{table}[H]
\centering\small\setlength{\tabcolsep}{6pt}
\caption{COCO val2017 (4{,}452 images): precision, recall, F1$_{.5}$ with a 95\%
bootstrap interval over images, F1$_{.75}$, recall of objects under one feature-grid
cell, and COCO AP with every category asked of every image. Moondream gives no confidences, so it has no AP.}
\label{tab:coco}
\begin{tabular}{@{}lcccccccc@{}}
\toprule
Model & Precision & Recall & F1$_{.5}$ & 95\% interval & F1$_{.75}$ & R $<$1 cell & AP$_{.5}$ & AP \\
\midrule
Moondream 2 \texttt{detect} & .518 & .695 & .594 & .571--.616 & .448 & .29 & -- & -- \\
Moondream 3.1 & .663 & \textbf{.707} & .684 & .669--.699 & .541 & .32 & -- & -- \\
YOLO11n & .706 & .530 & .606 & .598--.613 & .495 & -- & .529 & .378 \\
YOLO11x & .797 & .658 & .721 & .714--.728 & .632 & .29 & .692 & .527 \\
RF-DETR-M & .792 & .679 & \textbf{.731} & .724--.738 & .617 & \textbf{.33} & \textbf{.724} & \textbf{.538} \\
\rowcolor{rowtint} CM, rank 64 & .772 & .630 & .693 & .685--.701 & .542 & .21 & .631 & .448 \\
\rowcolor{rowtint} CM, rank 64, with tiles & .763 & .657 & .706 & .698--.713 & .585 & .29 & -- & -- \\
\rowcolor{rowtint} CM, rank 128 & \textbf{.801} & .616 & .696 & .688--.704 & .550 & .19 & .629 & .445 \\
\rowcolor{rowtint} CM, rank 128, with tiles & .739 & .686 & .711 & .703--.719 & .575 & .32 & .675 & .480 \\
\bottomrule
\end{tabular}
\end{table}

\begin{table}[H]
\centering\small\setlength{\tabcolsep}{7pt}
\caption{F1$_{.5}$ on the 1{,}725 Generated images that three models labelled, scored
against each labeller and against the boxes at least two of them agree on.}
\label{tab:labellers}
\begin{tabular}{@{}lcccc@{}}
\toprule
Model & Gemini 4 Carbon & Claude Opus 5.5 & GPT-6.2 Sol & Agreed \\
\midrule
Moondream 2 \texttt{detect} & .661 & .545 & .537 & .648 \\
Moondream 3.1 & \textbf{.805} & .663 & .639 & .785 \\
OWLv2-L & .691 & .553 & .562 & .654 \\
YOLO11n & .585 & .528 & .473 & .596 \\
YOLO11x & .741 & .651 & .595 & .749 \\
RF-DETR-M & .774 & \textbf{.678} & .624 & .779 \\
\rowcolor{rowtint} CM, rank 64 & .782 & .670 & .636 & .785 \\
\rowcolor{rowtint} CM, rank 64, with tiles & .795 & .653 & \textbf{.657} & .782 \\
\rowcolor{rowtint} CM, rank 128 & .789 & .674 & .644 & \textbf{.792} \\
\rowcolor{rowtint} CM, rank 128, with tiles & .792 & .646 & .654 & .773 \\
\bottomrule
\end{tabular}
\end{table}

\begin{table}[H]
\centering\small\setlength{\tabcolsep}{7pt}
\caption{Person detection on two MOT17 street scenes, every third frame.}
\label{tab:video}
\begin{tabular}{@{}lcccr@{}}
\toprule
Model & P & R & F1$_{.5}$ & s/frame \\
\midrule
Moondream 2 \texttt{detect} & .638 & .308 & .415 & .260 \\
Moondream 3.1 & .816 & .291 & .429 & .206 \\
\rowcolor{rowtint} CM r128, fast & .652 & .341 & .447 & .104 \\
\rowcolor{rowtint} CM r128, tiled & .559 & \textbf{.446} & \textbf{.496} & .418 \\
\rowcolor{rowtint} CM r64, COCO only, fast & \textbf{.851} & .241 & .376 & \textbf{.087} \\
\bottomrule
\end{tabular}
\end{table}

\begin{table}[H]
\centering\small\setlength{\tabcolsep}{7pt}
\caption{Unlabelled OOD animated video: 100 frames sampled every 5\,s from \emph{Superman: The Mad Scientist} (1941, public domain, 640$\times$480), run unprompted at each model's COCO-tuned threshold on one L40S. Because the clip has no ground-truth boxes, we report detection volume, frame coverage, and selected category counts.}
\label{tab:superman}
\begin{tabular}{@{}lccccccr@{}}
\toprule
Model & Boxes & Boxes/frame & Frames $\ge$1 box & \texttt{person} & \texttt{bird} & \texttt{airplane} & s/frame \\
\midrule
YOLO11x & 117 & 1.17 & 67\% & 68 & 5 & 0 & \textbf{.020} \\
\rowcolor{rowtint} CM r128, fast & 154 & 1.54 & 82\% & 84 & 16 & 6 & .095 \\
\rowcolor{rowtint} CM r128, tiled & 157 & 1.57 & 82\% & 87 & 17 & 6 & .229 \\
\bottomrule
\end{tabular}
\end{table}

\section{PR Curves, Areas, and Qualitative Examples}

\begin{figure}[H]
\centering
\includegraphics[width=0.92\textwidth]{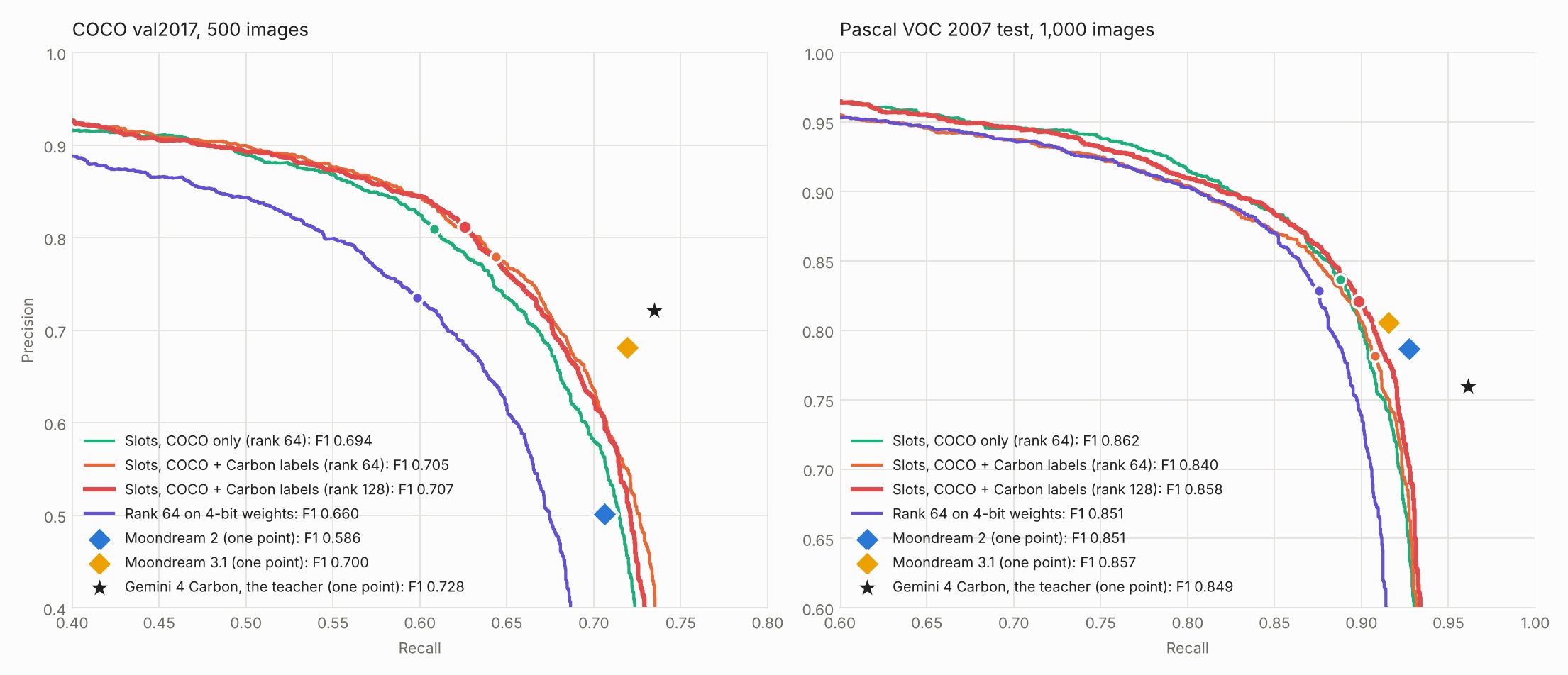}
\caption{Precision--recall curves on COCO and Pascal VOC, on the 500- and 1{,}000-image
samples that the teacher also labelled (solid: slot heads; dots: chosen threshold; markers: single-point models without confidences).
Adding Gemini~4 Carbon labels shifts the COCO curve outward toward Moondream~3.1 (raising F1 from 0.694 to 0.705/0.707), while the 4-bit head trails mainly at higher recall. On VOC, all BF16 heads track closely with Moondream~3.1 (0.840--0.862 vs.\ 0.857).}
\label{fig:pr}
\end{figure}

\begin{figure}[H]
\centering
\includegraphics[width=0.88\textwidth]{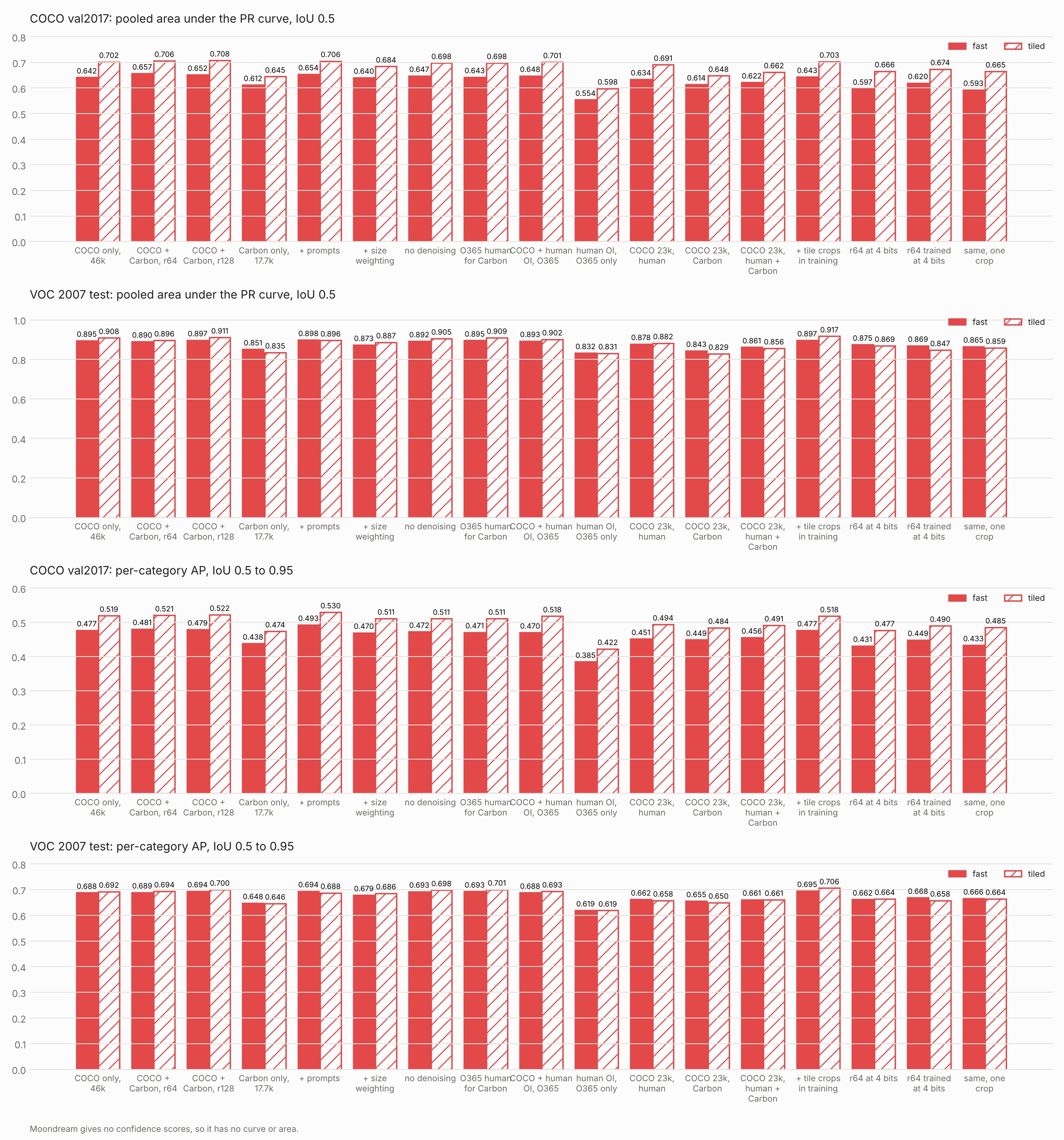}
\caption{Pooled area under the precision--recall curve (IoU 0.5) and per-category AP (IoU 0.5:0.95) across all 16 trained slot-head variants, without
tiles (solid) and with $2\times2$ tiles (hatched).
Tiling consistently improves COCO PR area (+0.04 to +0.06, e.g.\ 0.652$\rightarrow$0.708 for COCO + Carbon r128) and AP (+0.04) by recovering small objects, whereas on VOC---where objects are larger---fast and tiled scores stay nearly identical.}
\label{fig:areas}
\end{figure}

\begin{figure}[H]
\centering
\includegraphics[width=0.95\textwidth]{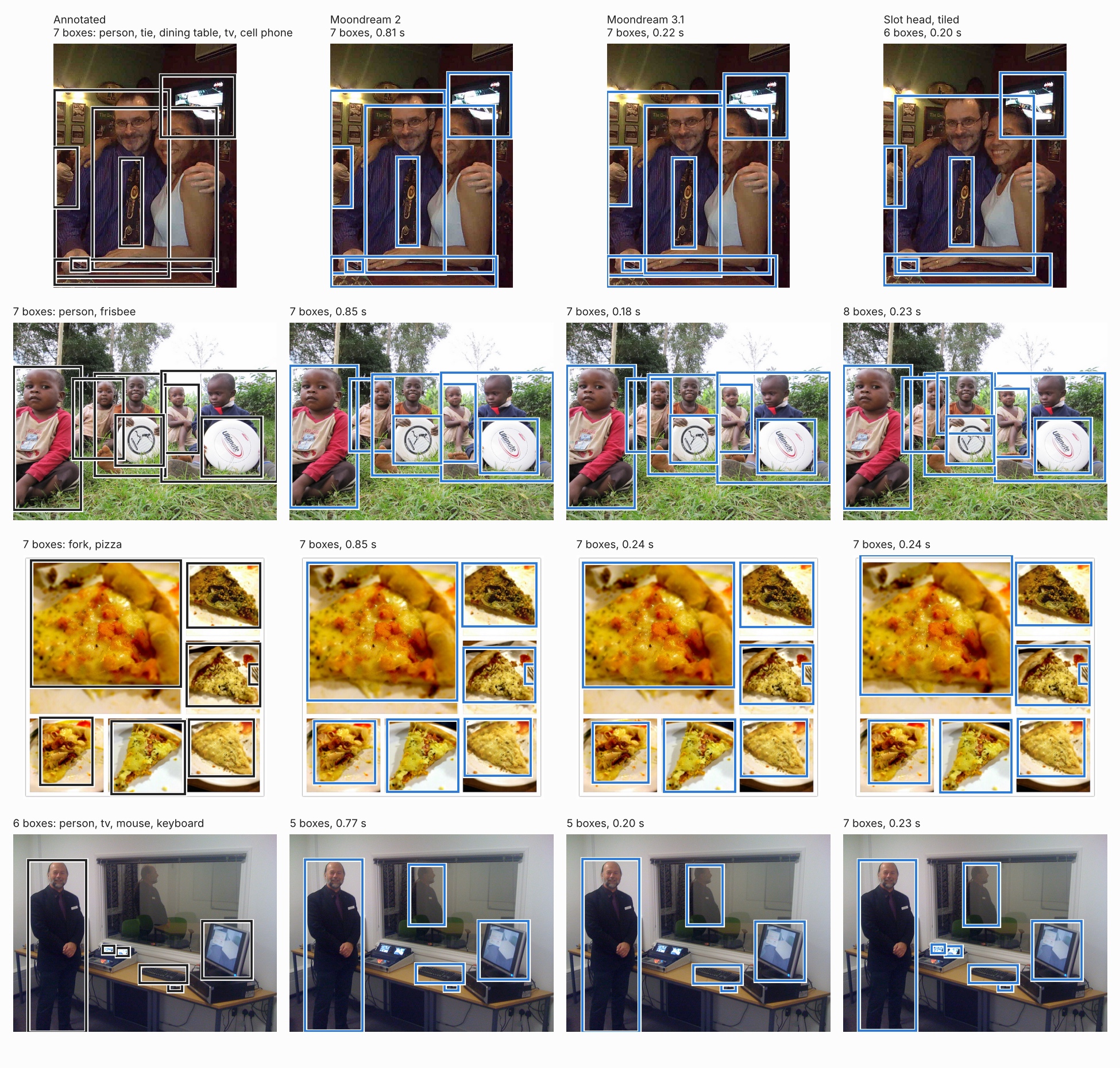}
\caption{Qualitative examples on four COCO val2017 images (annotated ground truth, Moondream~2, Moondream~3.1, and tiled slot head, with box counts and s/img).
The tiled slot head matches Moondream~3.1 on crowded scenes and small objects (such as the fork on the pizza collage and the studio monitors) at steady latency (0.20--0.24\,s), while Moondream~2 takes 0.77--0.85\,s when prompted across multiple categories.}
\end{figure}

\begin{figure}[H]
\centering
\includegraphics[width=0.95\textwidth]{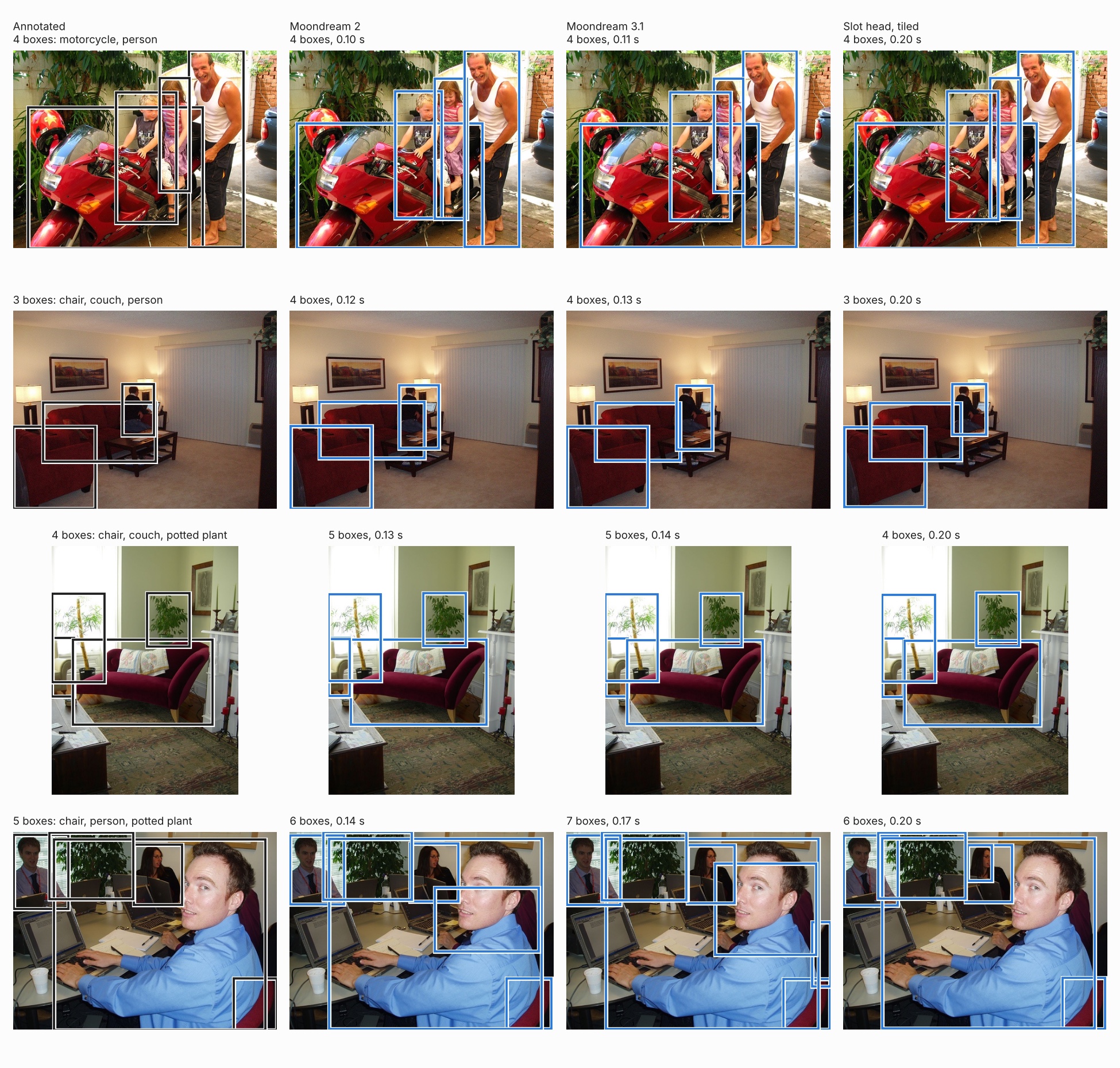}
\caption{Qualitative examples on four unseen Pascal VOC 2007 test images.
On larger, prominent objects, the slot head localises each object cleanly and avoids the duplicate boxes that Moondream~2 and Moondream~3.1 occasionally emit on overlapping furniture and people (e.g.\ matching the exact 3- and 4-box annotations in rows 2 and 3).}
\end{figure}

\begin{figure}[H]
\centering
\includegraphics[width=0.95\textwidth]{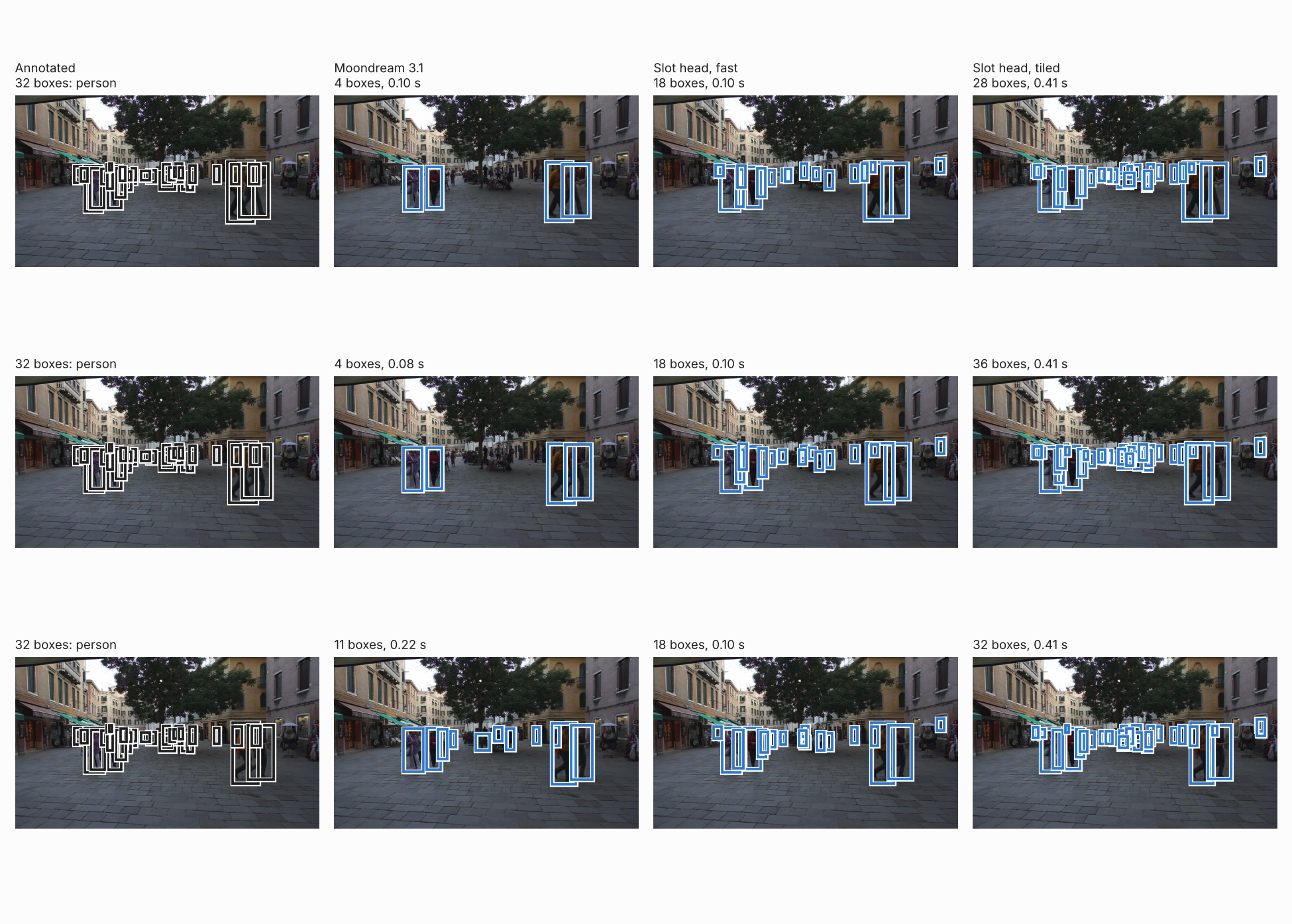}
\caption{MOT17-09, frames 1, 4, and 7 (every third frame), people only (32 annotated boxes per frame).
In dense crowds, Moondream~3.1 stops early and returns only 4--11 boxes per frame (0.08--0.22\,s), whereas the fast slot head detects 18 people consistently in 0.10\,s/frame and tiling recovers 28--36 people across the distant crowd at 0.41\,s/frame.}
\label{fig:mot}
\end{figure}

\begin{figure}[H]
\centering
\includegraphics[width=0.98\textwidth]{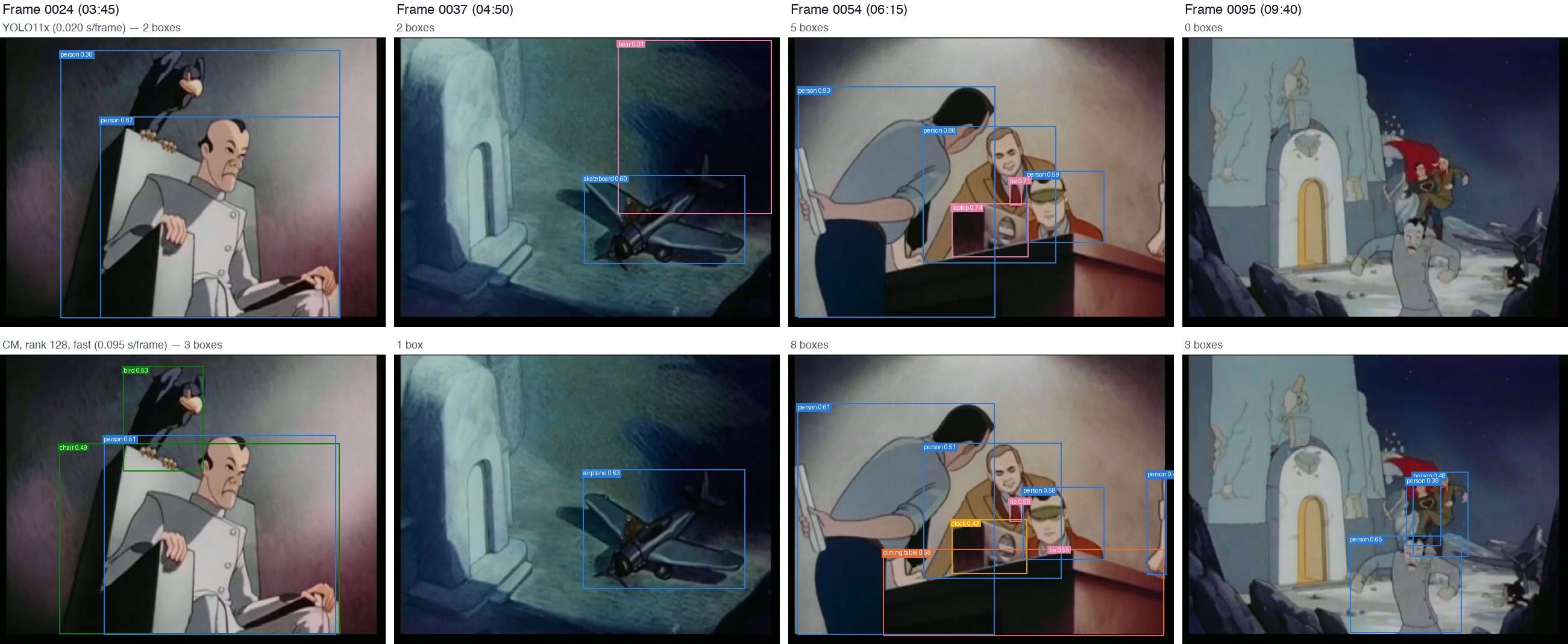}
\caption{Unprompted detections on four frames from \emph{Superman: The Mad Scientist} (1941): YOLO11x (top, 0.020\,s/frame) vs.\ fast rank-128 CM (bottom, 0.095\,s/frame), each at its COCO-tuned threshold.
On hand-drawn animation, CM cleanly localises the vulture (\texttt{bird}), \texttt{chair}, \texttt{airplane}, newsroom characters, and fleeing figures, whereas YOLO11x mislabels the plane as \texttt{skateboard} and shadow as \texttt{bear} (frame 0037) and misses all three characters in the final action frame (frame 0095).}
\label{fig:superman}
\end{figure}
\end{document}